\documentclass[11pt]{article}
\usepackage[preprint]{acl}
\usepackage{times}
\usepackage{latexsym}
\usepackage[T1]{fontenc}
\usepackage[utf8]{inputenc}
\usepackage{microtype}
\usepackage{inconsolata}
\usepackage{graphicx}
\usepackage{amsmath,amssymb}
\usepackage{booktabs}
\usepackage{tabularx}
\usepackage{tikz}
\usepackage{colortbl}
\usepackage{pgfplots}
\usepgfplotslibrary{groupplots}
\pgfplotsset{compat=1.18}
\definecolor{TableHeader}{HTML}{E7EEF5}
\definecolor{TableSection}{HTML}{EDF3F8}
\definecolor{TableStripe}{HTML}{F7F9FB}
\definecolor{TableEmbedding}{HTML}{FCEEF1}
\definecolor{TableEncoding}{HTML}{EAF6EF}
\definecolor{TableLatent}{HTML}{F1EDFA}

\title{Representing Text for Continuous Diffusion Language Models}
\author{
  \begin{tabular}{@{}c@{\qquad}c@{\qquad}c@{}}
    Shuze Liu & Lincan Li & Yushun Dong \\
    \normalfont Florida State University &
    \normalfont Florida State University &
    \normalfont Florida State University \\
    \normalfont\texttt{sl26u@fsu.edu} &
    \normalfont\texttt{ll24bb@fsu.edu} &
    \normalfont\texttt{yd24f@fsu.edu}
  \end{tabular}
}
\hypersetup{pdfauthor={Shuze Liu, Lincan Li, Yushun Dong}}

\begin{document}
\maketitle
\begin{abstract}
Continuous diffusion language models (DLMs) generate text by updating continuous states and recovering discrete tokens from them.
Representation choice determines the objects being generated and shapes model training, text recovery, generation capabilities, and computational cost.
Existing surveys cover representations within broader reviews of diffusion-based language generation, motivating a focused account of these choices and their design implications.
We survey token-aligned feature representations, vocabulary-indexed and bitwise representations, and span-level latent representations.
For each family, we examine how representations are constructed, incorporated into training, generated, and decoded into text.
We synthesize published analyses and experimental evidence to identify recurring characteristics and trade-offs.
The reviewed evidence shows that accurate reconstruction alone does not ensure suitability for generation, while computational efficiency depends on both continuous modeling and text recovery.
These observations motivate designing representations jointly with the generator, decoder, and task requirements.
We conclude with recommendations and research directions concerning representation learning, compression, and granularity, providing a reference for selecting and developing representations for future research on continuous language generation.

\end{abstract}

\section{Introduction}
\label{sec:introduction}
\begin{figure*}[t]
    \centering
    \includegraphics[width=0.98\textwidth]{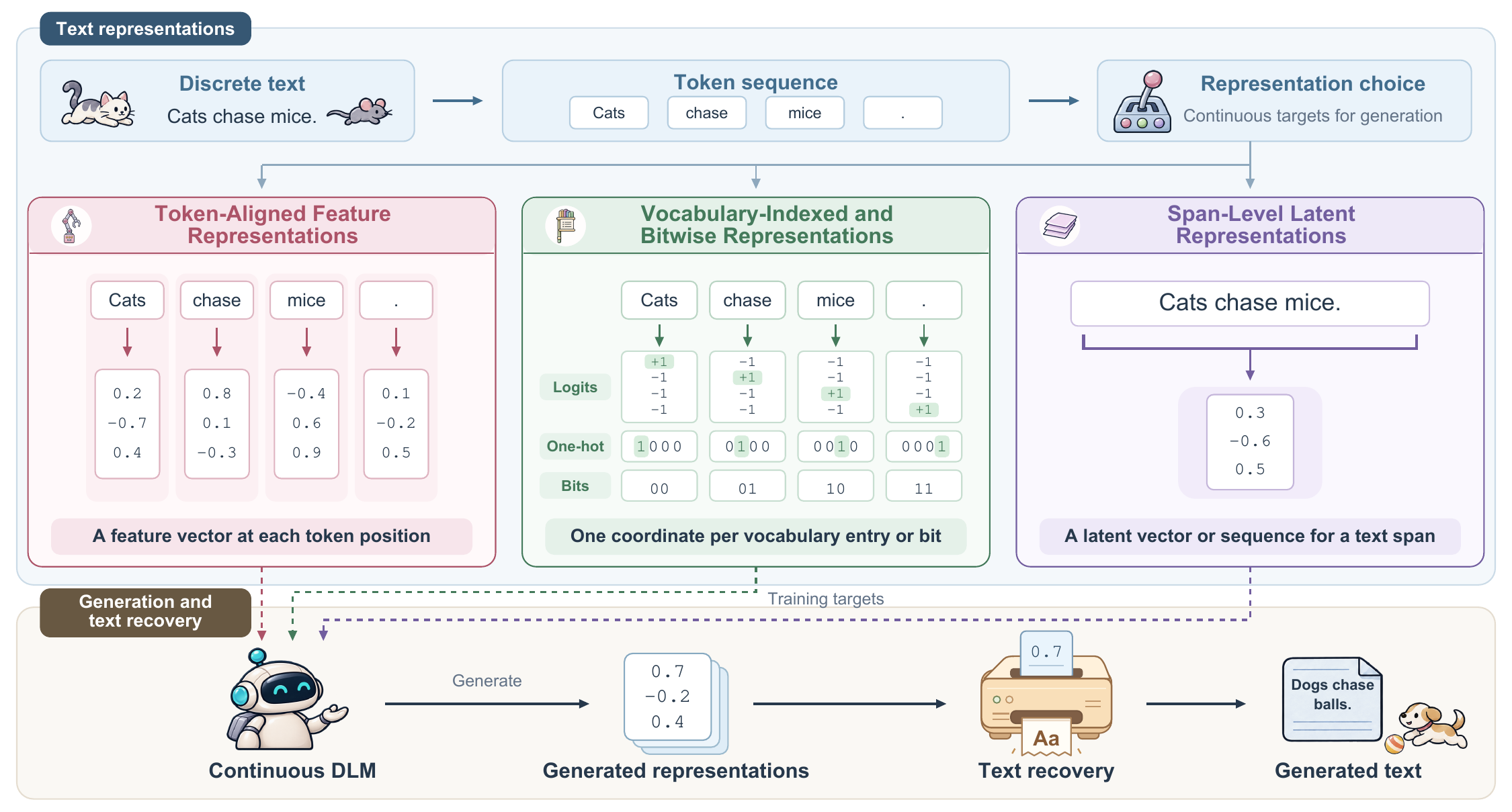}
    \caption{Text representation choices for continuous DLMs. The top panel shows how one input yields three types of training targets.
    The bottom panel shows generation in the chosen space and recovery of tokens.}
    \label{fig:framework}
\end{figure*}

Diffusion and flow models offer an approach to language generation in which an initial random state is progressively transformed into text~\citep{li2022diffusionlm,lee2026fmlm}.
In continuous formulations, this transformation operates on numerical representations that must ultimately be converted into discrete tokens~\citep{dieleman2022cdcd,hu2026elf}.
The choice of representation therefore defines both what the model generates and how its output connects to language.
Existing approaches use representations with different structures, learning requirements, and recovery mechanisms~\citep{li2022diffusionlm,mahabadi2024tess,lovelace2023latent}.
Figure~\ref{fig:framework} illustrates these representation choices and their role in text generation.
For researchers developing continuous diffusion language models (DLMs), representation choice guides pretrained-component selection, training objectives, and text recovery.
We use continuous DLMs as an umbrella for diffusion, flow matching, flow maps, and Bayesian flows with continuous generation states.
A systematic account connects these choices to intended capabilities and the available computational resources.

Representation design couples generation and text recovery.
A space that supports accurate reconstruction or discriminative language understanding need not provide suitable targets for continuous generation~\citep{meshchaninov2025cosmos,zhang2026diffusibility}.
Generated vectors can also differ from clean encoder outputs, motivating recovery mechanisms trained to tolerate representation errors~\citep{shabalin2024tencdm}.
Compressing text into fewer continuous positions can reduce generation cost, while the decoder remains part of the generation process~\citep{lovelace2023latent}.
We examine these choices through four questions.

\noindent\textbf{RQ1: What continuous representations are used for language generation?}
Methods generate feature vectors at token positions, states indexed by vocabulary entries or bit positions, or latents that jointly represent text spans~\citep{li2022diffusionlm,mahabadi2024tess,lovelace2023latent}.
We examine their construction and organization for continuous generation.

\noindent\textbf{RQ2: How do representation choices shape model training?}
Predefined codes, pretrained features, and jointly learned representations impose different requirements on training and supervision~\citep{mahabadi2024tess,shabalin2024tencdm,meshchaninov2026ldlm}.
We examine how reconstruction, alignment, and token-level supervision shape generation targets.

\noindent\textbf{RQ3: How do representation choices shape generation and text recovery?}
Token-aligned states and span-level latents provide different interfaces for conditioning and decoding~\citep{gong2023diffuseq,lovelace2023latent,zhu2025sld}.
We compare direct token readouts, parallel decoders, and autoregressive recovery~\citep{lee2026fmlm,shabalin2024tencdm,shen2026codar}.

\noindent\textbf{RQ4: What trade-offs and design insights emerge from existing studies?}
Published analyses and experiments provide evidence about learning stability, text recovery, generation capabilities, and computational cost~\citep{gao2024difformer,ye2024dinoiser,meshchaninov2025cosmos,batzolis2026cobit}.
We synthesize this evidence into trade-offs and representation-design recommendations.

\noindent\textbf{Contribution and Uniqueness.}
Existing surveys cover modeling paradigms and technical components~\citep{li2023narsurvey,zou2023nlpsurvey,zhao2025technical}, generation tasks~\citep{yi2024textsurvey}, or broader training and inference developments~\citep{li2025dlmsurvey}.
These reviews discuss representations within broader accounts of modeling and generation, leaving their construction and design implications distributed across topics.
Our survey focuses on representation choices in continuous DLMs.
First, we group methods into \emph{token-aligned feature representations}, \emph{vocabulary-indexed and bitwise representations}, and \emph{span-level latent representations}.
Second, we review how representations are constructed, learned, generated, and decoded, synthesizing experimental evidence on their design trade-offs.
Third, we derive practical recommendations for representation selection and further development in continuous DLMs.

\section{Preliminaries}
\label{sec:preliminaries}
\subsection{Continuous Text Representations}
\label{sec:representation_generation}
Let $x=(x_1,\ldots,x_L)$ be a length-$L$ text sequence over vocabulary $\mathcal{V}$.
We write representation construction and recovery as
\begin{equation}
    z_{\mathrm{data}}=E(x),\qquad
    \hat{x}\sim D(\cdot\mid\hat{z}_{\mathrm{data}}),
    \label{eq:representation_recovery}
\end{equation}
Here $z_{\mathrm{data}}\in\mathcal{Z}$ is the clean target representation, $\hat{z}_{\mathrm{data}}$ is its generated counterpart, and $D$ recovers text $\hat{x}$.
The encoder $E$ can use a coding rule, an embedding lookup, or a learned network.
The recovery rule $D$ can be deterministic or probabilistic~\citep{li2022diffusionlm,mahabadi2024tess,lovelace2023latent}.
These symbols describe functional roles rather than requiring separate neural modules.
For a probabilistic encoder, $E(x)$ denotes the representation supplied to the generative model, which can be a sample or a statistic such as the mean.
For $M$ vectors of dimension $d$, $\mathcal{Z}\subseteq\mathbb{R}^{M\times d}$; $M$ can differ from $L$~\citep{lovelace2023latent}.
Conditioning inputs are omitted.

\subsection{Continuous Diffusion and Flow Models}
\label{sec:continuous_generation}
Let $z_t$ denote the continuous generation state at time $t\in[0,1]$, using the convention that $t=0$ is the initial state and $t=1$ is the data endpoint.
A denoiser prediction is a network output used to update the state.
Discrete-state models can also use continuous time~\citep{li2025dlmsurvey}.

\paragraph{Continuous diffusion.}
Gaussian diffusion perturbs representations according to
\begin{equation}
    z_t=\alpha_t z_{\mathrm{data}}+\sigma_t\epsilon,
    \quad \epsilon\sim\mathcal{N}(0,I),
    \label{eq:gaussian_path}
\end{equation}
where $I$ is the identity covariance and $\alpha_t,\sigma_t$ control signal and noise~\citep{ho2020ddpm,song2021sde}.
The idealized endpoints use $(\alpha_0,\sigma_0)=(0,1)$ and $(\alpha_1,\sigma_1)=(1,0)$; practical schedules can approximate these limits.
A network predicts noise, clean representations, or the score $\nabla_{z_t}\log p_t(z_t)$ of the intermediate density $p_t$; reverse diffusion or a corresponding SDE/ODE generates representations for text recovery~\citep{song2021sde,li2022diffusionlm}.

\paragraph{Flow Matching and Flow Maps.}
Flow Matching learns a velocity field $v_\theta$ along a probability path~\citep{lipman2023flowmatching}.
For independently sampled noise and data with linear path $z_t=(1-t)\epsilon+t z_{\mathrm{data}}$, a squared-error objective fits $v_\theta$ to $z_{\mathrm{data}}-\epsilon$.
Generation integrates
\begin{equation}
    \frac{\mathrm{d}z_t}{\mathrm{d}t}=v_\theta(z_t,t)
    \label{eq:flow_matching}
\end{equation}
from noise to data~\citep{hu2026elf,lee2026fmlm}.
A flow map $\Phi_\theta(z_t,t,s)$ instead predicts transport over a finite interval $0\leq t<s\leq1$, enabling fewer generation updates~\citep{lee2026fmlm}.
These Euclidean formulations introduce common mechanisms without requiring all representations to share their geometry or objectives.
The taxonomy uses the representation and coordinates of the generation state updated by the sampler.

\section{Taxonomy}
\label{sec:taxonomy}
\begin{figure*}[t]
    \centering
    \resizebox{\textwidth}{!}{\input{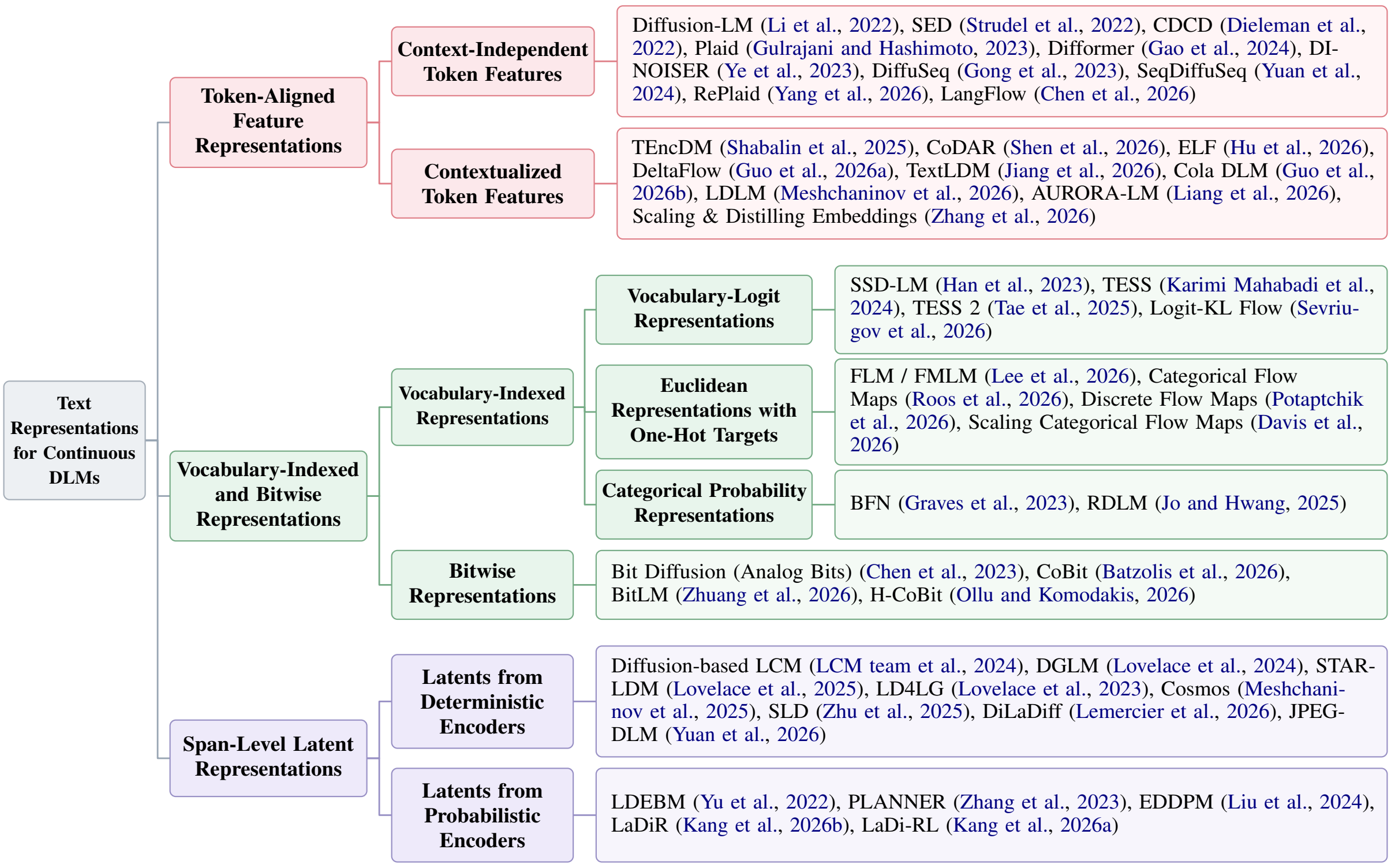}}
    \caption{A taxonomy of text representations for continuous DLMs. Representative methods appear on the right.}
    \label{fig:taxonomy}
\end{figure*}

Figure~\ref{fig:taxonomy} classifies text representations by how they organize the continuous generation state in each method's main configuration.
A denoiser can predict vocabulary probabilities while the sampler still updates vectors in a learned space.

We first check whether the sampler's coordinates correspond to vocabulary entries or codeword bits.
CoBit remains bitwise when a codeword expands to several tokenizer tokens~\citep{batzolis2026cobit}.
For learned vectors, we distinguish token-aligned positions from spans encoded jointly.

In \textbf{Token-Aligned Feature Representations}, each token position has a learned feature vector.
The target vector can depend on token identity alone or also on context~\citep{li2022diffusionlm,shabalin2024tencdm,jiang2026textldm}.

\textbf{Vocabulary-Indexed and Bitwise Representations} assign each coordinate to a vocabulary entry or to a bit position in a codeword.
Within the vocabulary branch, logits, Euclidean states with one-hot targets, and categorical distributions define different representations of the generation state or path~\citep{mahabadi2024tess,lee2026fmlm,graves2023bfn,batzolis2026cobit}.

\textbf{Span-Level Latent Representations} jointly encode a text span in one or more vectors without one-to-one token alignment~\citep{lovelace2023latent}.
A span can be a sentence, a passage, or the entire text being encoded.
Deterministic encoders map each span to a fixed representation, while probabilistic encoders define a conditional distribution over its representations~\citep{zhang2023planner}.

\section{Token-Aligned Feature Representations}
\label{sec:token}
These models generate a learned feature vector at each token position, with targets drawn from a lookup table or a contextual encoder that incorporates available context from other tokens in the sequence~\citep{li2022diffusionlm,hu2026elf}.

\subsection{Context-Independent Token Features}
\label{sec:token_noncontextual}
The target at each position depends only on the token type, typically through a lookup $e:\mathcal{V}\rightarrow\mathbb{R}^{d}$ giving $E(x)=[e(x_1),\ldots,e(x_L)]$.
Diffusion-LM jointly learns the embedding table and diffusion model with discrete reconstruction supervision, whereas SED fixes the table and learns a token readout~\citep{li2022diffusionlm,strudel2022sed}.
These choices respectively adapt the targets to generation or keep them stationary during training.

Discrete supervision also shapes embedding predictions.
CDCD learns normalized embeddings with cross-entropy and interpolates token-conditional scores using predicted token probabilities~\citep{dieleman2022cdcd}.
Plaid optimizes a variational text-likelihood bound over embeddings and model parameters, constructing clean predictions as probability-weighted vocabulary vectors~\citep{gulrajani2023plaid}.
Both use learned embedding targets and predict token probabilities internally.
These predictions help update the generation state in embedding space.

Embedding geometry interacts with corruption and supervision.
Difformer counters embedding collapse with a token-recovery anchor loss and rescales noise to avoid denoising degeneration~\citep{gao2024difformer}.
DINOISER finds that weak corruption can make token identity recoverable without sufficient context use, motivating noise adjustment~\citep{ye2024dinoiser}.
Its experiments connect this effect to embedding dimension: a noise schedule must account for how readily the representation reveals individual tokens, rather than treating corruption strength independently of the target space.

Lookup targets also support different conditioning mechanisms: DiffuSeq corrupts target embeddings concatenated with source embeddings, while SeqDiffuSeq uses an encoder--decoder architecture~\citep{gong2023diffuseq,yuan2024seqdiffuseq}.
RePlaid scales Plaid's framework; LangFlow instead generates lookup vectors through Flow Matching~\citep{yang2026replaid,chen2026langflow}.

\subsection{Contextualized Token Features}
\label{sec:token_contextual}
Contextual targets $E(x)=[h_1,\ldots,h_L]$ incorporate surrounding text or the available prefix into each $h_i\in\mathbb{R}^{d}$.
TEncDM diffuses frozen pretrained-encoder outputs; ELF's default configuration uses frozen T5 representations with Flow Matching~\citep{shabalin2024tencdm,hu2026elf}.
The encoder supplies training targets, without requiring unknown target text during generation.

Position-aligned autoencoders can learn these targets specifically for generation.
TextLDM uses a Transformer VAE with reconstruction, KL regularization, and pretrained-feature alignment, then learns its prior~\citep{jiang2026textldm}.
Cola DLM uses causal VAE representations with a block-causal flow prior and continues joint training with a reference-encoder regularizer~\citep{guo2026cola}.
LDLM transforms frozen language-model features through a trainable encoder, jointly learning its space with diffusion and recovering features before tokens~\citep{meshchaninov2026ldlm}.
AURORA-LM uses learned queries with expanding prefix visibility, retaining one position per token in its main configuration~\citep{liang2026aurora}.
These autoencoders use token-aligned latents in their main configurations.
Cola DLM also evaluates a variant that maps pairs of tokens to one latent within its causal autoencoder~\citep{guo2026cola}.

Text recovery ranges from separate decoders to shared networks.
TEncDM trains a parallel Transformer decoder on perturbed representations; CoDAR uses frozen Qwen3-Embedding targets with an autoregressive decoder~\citep{shabalin2024tencdm,shen2026codar}.
ELF shares its network between continuous generation and token decoding, supervising recovery under token-wise corruption~\citep{hu2026elf}.
Separate decoders provide recovery capacity, whereas sharing reuses the generation network; autoregressive recovery uses previous tokens to resolve ambiguity.
Within this framework, \citet{zhang2026diffusibility} adapt an encoder using teacher-decoded soft probabilities, reshaping neighborhoods to improve recovery from generated vectors.
Supervising these decoded distributions preserves plausible alternatives that hard labels or direct vector matching would treat differently, making the recovery interface part of representation adaptation.
DeltaFlow retains ELF's representation and recovery interface while replacing most attention layers with recurrent blocks for sequence modeling~\citep{guo2026deltaflow}.

\section{Vocabulary-Indexed and Bitwise Representations}
\label{sec:token_encodings}
These models use continuous states whose coordinates correspond to vocabulary entries or bit positions~\citep{mahabadi2024tess,lee2026fmlm,batzolis2026cobit}.

\subsection{Vocabulary-Indexed Representations}
\label{sec:vocabulary_indexed}
Each coordinate corresponds to a vocabulary entry.
A one-hot target identifies a single vocabulary entry, while a categorical distribution can assign probability to several entries.
The following designs differ in how they use these coordinates to define the generation state or path.

\noindent\textbf{Vocabulary-Logit Representations.}
SSD-LM represents token $x_i$ by a vocabulary-score vector $c(x_i)$ with value $+k$ at coordinate $x_i$ and $-k$ elsewhere, for $k>0$~\citep{han2023ssdlm}.
Gaussian corruption acts on $E(x)=[c(x_1),\ldots,c(x_L)]$, while softmax supplies probability inputs to the network.
Despite the original simplex terminology, noisy logits can be negative and unnormalized.
SSD-LM generates successive blocks; TESS retains the code but generates full targets in parallel, remapping predicted tokens to the code before re-noising~\citep{mahabadi2024tess}.
TESS 2 extends this representation to instruction-following generation through autoregressive-model adaptation and instruction tuning~\citep{tae2025tess2}.

Logit-KL Flow Matching interpolates logits of smoothed categorical endpoints, yielding a softmax path formulated as a KL-geodesic~\citep{sevriugov2026logitkl}.
Smoothing avoids infinite log coordinates at one-hot endpoints.
Logit-KL uses logits to define the path and softmax to express the same path on the probability simplex.

\noindent\textbf{Euclidean Representations with One-Hot Targets.}
FLM constructs paths from Gaussian noise to one-hot targets in $\mathbb{R}^{L\times|\mathcal{V}|}$ and recovers tokens by argmax~\citep{lee2026fmlm}.
Posterior-probability predictions determine its velocity, but intermediate states need not be nonnegative or normalized.
FMLM learns finite-interval mappings in the same space for few-step generation.
Neither requires learned target embeddings or an auxiliary decoder.
A simplex-valued prediction and a simplex-valued trajectory are therefore distinct choices: the former constrains the denoiser output, while the latter constrains intermediate generation states.
Categorical Flow Maps and Discrete Flow Maps likewise exploit categorical endpoints with simplex-valued denoisers~\citep{roos2026cfm,potaptchik2026dfm}.
Scaling Categorical Flow Maps extends Gaussian--one-hot modeling to large-scale training, identifying sequence-by-vocabulary tensors as a computational burden~\citep{davis2026scalingcfm}.

\noindent\textbf{Categorical Probability Representations.}
BFN maintains normalized categorical input-distribution parameters, initially uniform, and refines them through Bayesian updates and joint neural prediction~\citep{graves2023bfn}.
Although updates can use logit coordinates, the maintained states represent beliefs over token identity.
Each probability coordinate corresponds to a vocabulary entry.
This interpretation survives refinement even though a neural network supplies context-dependent predictions over the whole sequence.
RDLM instead equips the simplex with the Fisher--Rao metric and maps square-root probabilities to a sphere for diffusion with one-hot endpoints~\citep{jo2025rdlm}.
BFN thus organizes refinement through Bayesian updates, while RDLM incorporates distribution geometry into the dynamics.

\subsection{Bitwise Representations}
\label{sec:bits}
Analog Bits represents the bits of discrete codes as real-valued coordinates during diffusion~\citep{chen2023analogbits}.
CoBit applies Gaussian corruption to text codes, predicting clean-bit probabilities for thresholding and inverse symbol mapping~\citep{batzolis2026cobit}.
Its OpenWebText configuration uses a reversible codec, so codes need not be binary token IDs.
For $|\mathcal{V}|$ symbols, $m=\lceil\log_2|\mathcal{V}|\rceil$ bits replace vocabulary-sized coordinates.
CoBit groups each code into one Transformer patch and combines independent-bit analytic denoising with a learned contextual residual.
Overall cost also depends on codec-induced sequence length.
Bitwise states reduce the number of coordinates per symbol, while span-level compression reduces the number of generation positions.

BitLM uses fixed 18-bit token IDs with continuous blockwise denoising conditioned on a causal backbone~\citep{zhuang2026bitlm}.
H-CoBit appends semantic-cluster bits to token codes and jointly denoises both channels, discarding cluster bits during recovery~\citep{ollu2026hierarchical}.
These designs add contextual or semantic guidance while retaining binary identity codes.

\section{Span-Level Latent Representations}
\label{sec:latent}
Span-level latent representations jointly encode a multi-token span in a vector or a sequence of vectors without one-to-one correspondence to token positions~\citep{lovelace2023latent,zhang2023planner}.
We distinguish encoders that define a single representation for each span from those that define a conditional distribution over representations.

\subsection{Latents from Deterministic Encoders}
\label{sec:deterministic_text}
Deterministic encoders supply targets $z=E_\phi(x)$.
Diffusion-based Large Concept Models (LCM) represent each sentence by a pretrained SONAR vector, generate subsequent vectors, and recover sentences through the SONAR decoder, adapted to perturbed embeddings~\citep{barrault2024lcm}.
DGLM encodes continuations with frozen Sentence-T5 and maps generated semantic vectors to soft prompts for an autoregressive decoder; STAR-LDM integrates this representation with diffusion planning and autoregressive language modeling~\citep{lovelace2024dglm,lovelace2025starldm}.

Other methods learn sets of codes from contextualized token embeddings.
LD4LG uses a Perceiver resampler to form a fixed-length sequence, then reconstructs features for a pretrained autoregressive decoder~\citep{lovelace2023latent}.
Cosmos aggregates features with learned queries and decodes through a decompressor and token projection, supervising both token and contextual-feature reconstruction~\citep{meshchaninov2025cosmos}.
SLD compresses sentences or dialogue utterances separately, using reconstruction, contrastive, and adversarial training; segment representations can be decoded in parallel~\citep{zhu2025sld}.

Representation learning can also be coupled to generation and recovery.
DiLaDiff learns compressed latents with a masked diffusion decoder, then trains and distills a continuous latent prior~\citep{lemercier2026diladiff}.
JPEG-DLM jointly learns its compressor, flow model, and decoding module with joint-embedding prediction and reconstruction objectives~\citep{yuan2026jpegdlm}.
Its targets evolve during training, whereas LD4LG and Cosmos establish their continuous representations before learning the diffusion prior.
\subsection{Latents from Probabilistic Encoders}
\label{sec:variational_text}
Probabilistic span encoders define a conditional distribution $q_\phi(z\mid x)$ over latent representations of the input span $x$.
Variational objectives can train these encoders and their text decoders~\citep{yu2022ldebm,zhang2023planner}.
PLANNER uses reconstruction and weighted KL regularization to learn a Gaussian posterior over fixed-length paragraph latents.
Its diffusion prior models the encoder means, which serve as plans for autoregressive text recovery~\citep{zhang2023planner}.
LDEBM couples variational encoding to an energy-based latent prior with learned reverse diffusion transitions and discrete symbols for text attributes~\citep{yu2022ldebm}.
EDDPM uses a Gaussian encoder with a learned mean and trains it jointly with latent diffusion and autoregressive decoding~\citep{liu2024eddpm}.

Probabilistic span encoders can also represent intermediate reasoning text.
LaDiR uses a VAE to encode each reasoning sentence into a latent block, generating blocks before conditioning answer generation on them~\citep{kang2026ladir}.
LaDi-RL instead compresses a short reasoning trajectory into one block and optimizes the latent generator and answer policy with reinforcement learning~\citep{kang2026ladirl}.
The encoded object remains text; these applications differ in span organization and in whether generated codes support text realization or directly condition an answer.
\section{Comparative Analysis}
\label{sec:comparison}
\begin{figure}[t]
\centering
\begingroup
\definecolor{generation0fill}{HTML}{E8AAB5}
\definecolor{generation0edge}{HTML}{945269}
\definecolor{generation1fill}{HTML}{A9D5B7}
\definecolor{generation1edge}{HTML}{4A785B}
\definecolor{generation2fill}{HTML}{C5BAE5}
\definecolor{generation2edge}{HTML}{6C5A99}
\begin{tikzpicture}
\begin{axis}[
    width=179pt, height=169pt, scale only axis,
    axis lines=box, tick align=outside, xtick pos=left, ytick pos=left,
    axis line style={black!75, line width=.55pt},
    tick label style={font=\small}, label style={font=\small},
    xlabel={GenPPL (log scale) $\downarrow$}, ylabel={Unigram entropy},
    xmode=log, log ticks with fixed point, minor x tick num=0,
    xmin=14, xmax=195, ymin=5.0, ymax=5.6,
    xtick={20,40,80,160}, ytick={5.0,5.1,5.2,5.3,5.4,5.5,5.6},
    yticklabel style={/pgf/number format/fixed, /pgf/number format/precision=1, /pgf/number format/fixed zerofill},
    grid=major, grid style={black!20, densely dotted},
    legend style={at={(0.982,0.016)}, anchor=south east, draw=black!60, fill=white,
                  font=\scriptsize, cells={anchor=west}, row sep=.15pt},
]
\addplot[only marks, mark=*, mark size=2.5pt,
    mark options={draw=generation0edge, fill=generation0fill,
                  fill opacity=.86, line width=.55pt}] coordinates {(36.53,5.25) (48.5,5.5) (34.3,5.46) (19.72,5.1) (21.228,5.084) (23.56,5.241) (17.8,5.45)};
\addlegendentry{Token-aligned features}
\addplot[only marks, mark=square*, mark size=2.5pt,
    mark options={draw=generation1edge, fill=generation1fill,
                  fill opacity=.86, line width=.55pt}] coordinates {(62.23,5.33) (168.3,5.17) (77.08,5.27) (27.06,5.26) (50.4,5.46)};
\addlegendentry{Vocabulary-indexed / bitwise}
\addplot[only marks, mark=diamond*, mark size=2.5pt,
    mark options={draw=generation2edge, fill=generation2fill,
                  fill opacity=.86, line width=.55pt}] coordinates {(108.7,5.53) (34.52,5.067)};
\addlegendentry{Span-level latents}
\node[anchor=west,font=\footnotesize,inner sep=1pt,text=black!88] (method0) at (axis cs:39.2,5.249) {LangFlow};
\node[anchor=center,font=\footnotesize,inner sep=1pt,text=black!88] (method1) at (axis cs:50,5.552) {RePlaid};
\node[anchor=center,font=\footnotesize,inner sep=1pt,text=black!88] (method2) at (axis cs:34.3,5.421) {LDLM};
\node[anchor=west,font=\footnotesize,inner sep=1pt,text=black!88] (method3) at (axis cs:15,5.146) {ELF-B};
\draw[black!48,line width=.4pt,shorten <=3pt] (axis cs:19.72,5.1) -- (method3);
\node[anchor=west,font=\footnotesize,inner sep=1pt,text=black!88] (method4) at (axis cs:16,5.027) {DeltaFlow-P};
\draw[black!48,line width=.4pt,shorten <=3pt] (axis cs:21.228,5.084) -- (method4);
\node[anchor=center,font=\footnotesize,inner sep=1pt,text=black!88] (method5) at (axis cs:25.8,5.194) {AURORA-LM-S};
\draw[black!48,line width=.4pt,shorten <=3pt] (axis cs:23.56,5.241) -- (method5);
\node[anchor=west,font=\footnotesize,inner sep=1pt,text=black!88] (method6) at (axis cs:15,5.553) {Distill. + ELF-M};
\draw[black!48,line width=.4pt,shorten <=3pt] (axis cs:17.8,5.45) -- (method6);
\node[anchor=west,font=\footnotesize,inner sep=1pt,text=black!88] (method7) at (axis cs:66,5.33) {FLM};
\node[anchor=east,font=\footnotesize,inner sep=1pt,text=black!88] (method8) at (axis cs:157,5.17) {FMLM};
\node[anchor=west,font=\footnotesize,inner sep=1pt,text=black!88] (method9) at (axis cs:83,5.27) {DFM (ESD)};
\node[anchor=center,font=\footnotesize,inner sep=1pt,text=black!88] (method10) at (axis cs:27.06,5.305) {CoBit-S};
\draw[black!48,line width=.4pt,shorten <=3pt] (axis cs:27.06,5.26) -- (method10);
\node[anchor=west,font=\footnotesize,inner sep=1pt,text=black!88] (method11) at (axis cs:54,5.46) {H-CoBit + PMS};
\node[anchor=west,font=\footnotesize,inner sep=1pt,text=black!88] (method12) at (axis cs:114.5,5.53) {DiLaDiff};
\node[anchor=center,font=\footnotesize,inner sep=1pt,text=black!88] (method13) at (axis cs:30.95,5.115) {JPEG-DLM};
\draw[black!48,line width=.4pt,shorten <=3pt] (axis cs:34.52,5.067) -- (method13);
\end{axis}
\end{tikzpicture}
\endgroup\par
\captionsetup{skip=3pt}
\caption{Reported OpenWebText generation (length 1,024). Each point represents one configuration.
Results use the generation settings reported by each source.
\mbox{Tables~\ref{tab:reported_unconditional} and~\ref{tab:additional_generation}} give scores and budgets.}
\label{fig:unconditional_generation}
\end{figure}
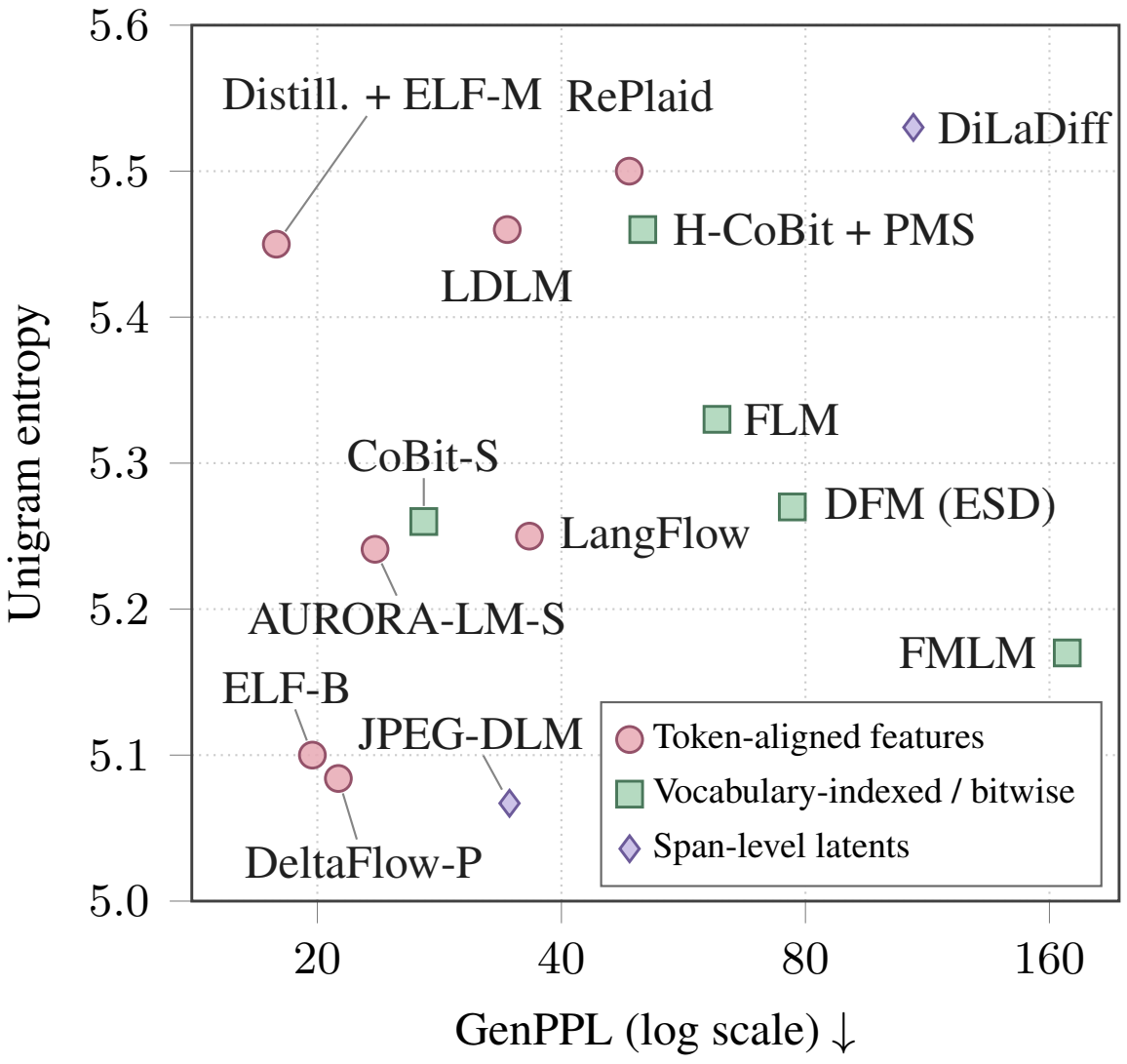

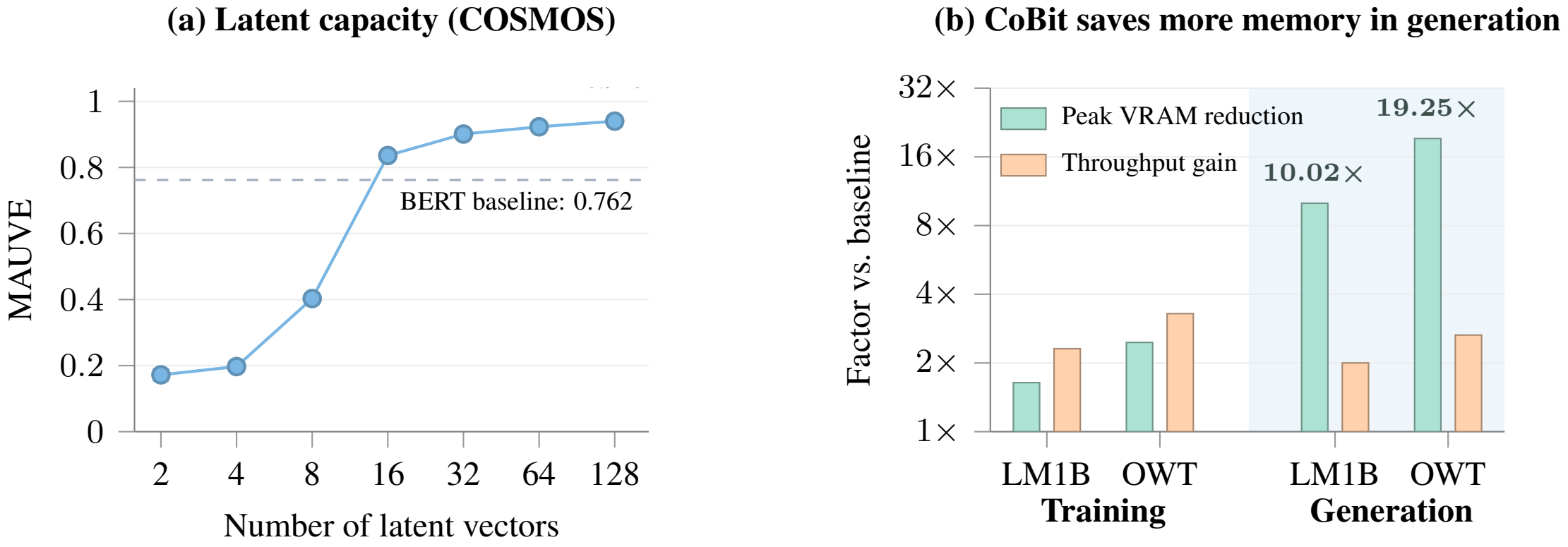
\begin{figure*}[t]
\centering
\begingroup
\definecolor{capacityblue}{HTML}{79B6E3}
\definecolor{costmint}{HTML}{ACE2D2}
\definecolor{costpeach}{HTML}{FFD1AD}
\definecolor{referencegray}{HTML}{A0ADBB}
\begin{tikzpicture}
\pgfplotsset{set layers}
\begin{groupplot}[
    group style={group size=2 by 1, horizontal sep=3.2cm},
    width=0.40\textwidth, height=0.30\textwidth,
    axis lines*=left,
    axis line style={black!50, thin},
    tick align=outside,
    tick style={black!40, thin},
    tick label style={font=\footnotesize},
    label style={font=\footnotesize},
    title style={font=\small\bfseries, at={(0.5,1.04)}, anchor=south},
    ymajorgrids=true,
    grid style={black!7, thin},
    legend style={font=\scriptsize, draw=none, fill=none,
                  cells={anchor=west}, inner sep=0pt,
                  column sep=5pt},
    clip=true,
]
\nextgroupplot[
    title={(a) Latent capacity (COSMOS)},
    xmin=0.65, xmax=7.45, ymin=0, ymax=1.04,
    xtick={1,2,3,4,5,6,7}, xticklabels={2,4,8,16,32,64,128},
    ytick={0,0.2,0.4,0.6,0.8,1.0},
    xlabel={Number of latent vectors}, ylabel={MAUVE},
]
\addplot[referencegray, dashed, semithick, domain=0.65:7.45] {0.762};
\node[font=\scriptsize,anchor=north east,inner sep=1pt,yshift=-2pt] at (axis cs:7.30,0.762) {BERT baseline: 0.762};
\addplot[capacityblue, thick, mark=*, mark size=2.2pt,
    mark options={draw=capacityblue!80!black, fill=capacityblue},
    error bars/.cd, y dir=both, y explicit]
coordinates {
    (1,0.172) +- (0,0.018)
    (2,0.197) +- (0,0.016)
    (3,0.403) +- (0,0.007)
    (4,0.836) +- (0,0.009)
    (5,0.901) +- (0,0.008)
    (6,0.923) +- (0,0.009)
    (7,0.940) +- (0,0.011)
};
\node[font=\scriptsize, anchor=south, yshift=5pt] at (axis cs:7,0.940) {0.940};

\nextgroupplot[
    title={(b) CoBit saves more memory in generation},
    ybar, bar width=7pt,
    xmin=0.5, xmax=5.05, ymin=1, ymax=32,
    ymode=log, log basis y=2, log origin=infty,
    ytick={1,2,4,8,16,32}, yticklabels={$1\times$,$2\times$,$4\times$,$8\times$,$16\times$,$32\times$},
    xtick={1,2,3.55,4.55}, xticklabels={LM1B,OWT,LM1B,OWT},
    extra x ticks={1.5,4.05}, extra x tick labels={Training,Generation},
    extra x tick style={grid=none, major tick length=0pt,
                        tick label style={font=\footnotesize\bfseries,yshift=-14pt}},
    ylabel={Factor vs.\ baseline},
    legend columns=1,
    legend style={at={(0.018,0.97)},anchor=north west,row sep=2pt,
                  legend image post style={xscale=0.70},column sep=2pt},
]
\begin{pgfonlayer}{axis background}
    \fill[capacityblue!13] (axis cs:2.79,1) rectangle (axis cs:5.05,32);
\end{pgfonlayer}
\addplot[bar shift=0pt, fill=costmint, draw=costmint!65!black, thin, area legend]
coordinates {(0.82,1.64) (1.82,2.46) (3.37,10.02) (4.37,19.25)};
\addlegendentry{Peak VRAM reduction}
\addplot[bar shift=0pt, fill=costpeach, draw=costpeach!65!black, thin, area legend]
coordinates {(1.18,2.31) (2.18,3.29) (3.73,2.00) (4.73,2.65)};
\addlegendentry{Throughput gain}
\node[font=\scriptsize\bfseries\boldmath, text=costmint!35!black, anchor=south, yshift=1pt]
    at (axis cs:3.37,10.02) {$10.02\times$};
\node[font=\scriptsize\bfseries\boldmath, text=costmint!35!black, anchor=south, yshift=1pt]
    at (axis cs:4.37,19.25) {$19.25\times$};
\end{groupplot}
\end{tikzpicture}
\endgroup
\caption{Latent capacity and model efficiency.
(a) COSMOS varies latent length for 128-token ROCStories generation.
Error bars show standard deviations and the dashed line marks the BERT baseline~\citep{meshchaninov2025cosmos}.
(b) CoBit's peak VRAM savings over a matched dense vocabulary baseline are largest during generation.
GH200 measurements use synthetic inputs and exclude text decoding~\citep{batzolis2026cobit}.}
\label{fig:capacity_cost}
\end{figure*}

We compare representations along four dimensions using Figures~\ref{fig:unconditional_generation} and~\ref{fig:capacity_cost}.
Appendix~\ref{app:reported_results} gives additional results and details the generation settings.

\paragraph{Symbol identity and representation geometry.}
Token positions, symbol identity, and linguistic similarity describe different properties of a representation.
A code can specify symbol identity independently of linguistic similarity.
RDLM models categorical distribution geometry, while H-CoBit adds semantic-cluster information~\citep{jo2025rdlm,ollu2026hierarchical}.
Learned spaces likewise require more than distinguishable clean targets: DINOISER finds that easy token recovery can reduce context use, and representation distillation identifies ambiguous recovery between plausible contextual candidates~\citep{ye2024dinoiser,zhang2026diffusibility}.
Among the configurations in Figure~\ref{fig:unconditional_generation}, the lowest GenPPL in each family is 17.80 for distilled embeddings with ELF-M, 27.06 for CoBit-S, and 34.52 for JPEG-DLM.
ELF-B and distilled ELF-M both score below 20 GenPPL, with a gap of 0.35 in reported unigram entropy.

\paragraph{Representation learning and generation.}
Predefined codes can supply targets without an encoder.
Pretrained features can be reused, and jointly learned spaces adapt to the generator~\citep{mahabadi2024tess,hu2026elf,yuan2026jpegdlm}.
Reusing pretrained features can leave a mismatch with generated states~\citep{zhang2026diffusibility}.
Joint learning can use token reconstruction to preserve information in the learned space~\citep{gao2024difformer,meshchaninov2026ldlm}.
On TinyStories, TextLDM's representation alignment improves generation ROUGE-L from 19.5 to 21.0, with token reconstruction accuracy at 99.60\% in both settings~\citep{jiang2026textldm}.
LDLM's controlled comparisons favor representation adaptation, and PLANNER shows a trade-off between reconstruction and robustness~\citep{meshchaninov2026ldlm,zhang2023planner}.
These findings motivate testing decoder robustness on generated states alongside clean reconstruction.

\paragraph{Representation size and compression.}
The families differ in state width and sequence length.
Token-aligned features use $L\times d$ coordinates and vocabulary-indexed states use $L\times|\mathcal{V}|$.
Binary codes reduce the width per symbol to $O(\log|\mathcal{V}|)$~\citep{davis2026scalingcfm,batzolis2026cobit}.
Span-level latent representations can shorten generation to $M<L$ positions~\citep{lovelace2023latent,meshchaninov2025cosmos,yuan2026jpegdlm}.
Width reduction and sequence compression offer distinct savings.
A short binary code retains symbol-level prediction, while a shorter latent sequence shifts more of text realization to the decoder.
In Figure~\ref{fig:capacity_cost}(a), COSMOS illustrates the quality cost of aggressive sequence compression.
In panel (b), CoBit's narrower prediction interface cuts peak generation memory to about one-tenth or less of the dense baseline, with a smaller gain in throughput.
Smaller states still require different update budgets and direct, autoregressive, or diffusion-based recovery, so complete cost depends on all three~\citep{lee2026fmlm,shen2026codar,lemercier2026diladiff}.
Parallel generation can require sequential recovery, while direct readout can retain a wide vocabulary-facing state.
Appendix~\ref{app:capacity_cost} compares these generation interfaces and details the measurement settings for the two studies.

\paragraph{Generation capabilities.}
Granularity shapes conditioning and control without restricting families to separate tasks: Appendix Table~\ref{tab:reported_conditional} documents summarization and paraphrasing across methods using token-aligned states or span-level latents.
Token alignment provides access to positions and lexical constraints; span-level latents support larger-unit planning and delegate wording to decoders~\citep{li2022diffusionlm,mahabadi2024tess,barrault2024lcm,zhu2025sld}.
Capabilities also vary within families: SSD-LM and TESS both use vocabulary logits but differ in generation organization and reported QQP performance~\citep{mahabadi2024tess}.
LaDiR uses span-level latent generation for reasoning, conditioning answers on codes without first realizing textual reasoning~\citep{kang2026ladir}.
Control and task support thus depend on conditioning and recovery as well as the chosen representation granularity within the generation pipeline.

\section{Challenges and Future Directions}
\label{sec:challenges}
The analysis suggests three directions for representation design and development.

\paragraph{Learning representations for generation.}
Designers should evaluate recovery from perturbed and generated states alongside clean reconstruction~\citep{meshchaninov2025cosmos,zhang2026diffusibility}.
For joint learning, objectives must also preserve information~\citep{gao2024difformer,meshchaninov2026ldlm}.
A promising direction is to coordinate information retention, ease of generative modeling, and robust recovery.
Experiments with matched architectures and training budgets can show when frozen representations suffice and when adaptation or joint learning improves generation.
Perturbations can also be calibrated to the errors observed in generated states because small input noise may miss failures that appear at inference.

\paragraph{Designing compression together with decoding.}
Compression should preserve task-relevant details while reducing complete generation cost.
Designers should vary latent length and width, measure end-to-end latency and memory, and report prior and decoding costs separately~\citep{meshchaninov2025cosmos,yuan2026jpegdlm,lemercier2026diladiff}.
Future work could allocate capacity by content complexity and coordinate allocation with recovery instead of compressing every span at the same rate.
Allocation should preserve names, numbers, and task-critical details.
An adaptive encoder could assign more latent positions to information-dense spans.
Evaluating the resulting models should track which details survive decoding and whether reduced prior computation translates into faster text generation.
Comparisons at matched output quality could reveal when reducing the number of latent positions saves computation even after accounting for extra decoding work.

\paragraph{Matching granularity to task requirements.}
Lexical editing requires access to specified tokens, whereas semantic planning requires larger units whose decoders retain necessary details~\citep{li2022diffusionlm,mahabadi2024tess,barrault2024lcm,zhu2025sld}.
Coordinating span-level planning with token-level realization is a promising direction for combining global coherence and local control.
A useful test would pair global requirements, such as maintaining event order, with local constraints, such as preserving named entities.
Separate scores would distinguish failures of global coherence from violations of local constraints in the generated text.

\section{Conclusion}
\label{sec:conclusion}
This survey groups representations for continuous DLMs into token-aligned feature representations, vocabulary-indexed and bitwise representations, and span-level latents.
We review their construction, training, generation, and decoding, and synthesize implications for learnability, text recovery, capabilities, and cost.
Representation choice should account for the generator, decoder, and task together.
Comparisons should track which details survive decoding and measure the end-to-end cost of producing the final text.

\section*{Limitations}
This survey focuses on the text representations used by continuous DLMs.
It does not provide a comprehensive review of discrete-state DLMs or of all training and sampling techniques within continuous models.
Our taxonomy groups methods by the representation of their generation state.
Architectures, conditioning, and decoders also vary within each family.
The resulting categories therefore provide a representation perspective rather than a complete characterization of individual systems.

Our comparative analysis and design recommendations synthesize evidence reported in the reviewed papers.
These studies use different datasets, model scales, training objectives, and generation configurations, which limits the extent to which observed differences can be attributed to representation choices alone.
We do not conduct a unified experimental evaluation, and our qualitative findings do not establish a universally superior representation or guarantee the same tradeoffs under other settings.

\bibliography{references}

\appendix
\section{Reported Results and Evaluation Settings}
\label{app:reported_results}
The quantitative summaries transcribe results from the cited papers rather than rerunning their systems.
Table~\ref{tab:additional_generation} adds LM1B results and shorter OpenWebText configurations.

\paragraph{Unconditional generation.}
Table~\ref{tab:reported_unconditional} shows GPT-2 Large GenPPL on OpenWebText at length 1,024.
Budgets use the source definitions of steps and network function evaluations (NFEs).
LangFlow's paired GenPPL and entropy values come from its appendix NFE comparisons.
RePlaid uses ancestral sampling with self-conditioning; LDLM uses 256 NFEs.
ELF-B uses 64 SDE steps with self-conditioning and classifier-free guidance (CFG) of 3; DeltaFlow-P uses 32 SDE steps with CFG 3; AURORA-LM-S uses 64 SDE-DPM++ steps with self-conditioning and CFG 4.
The distilled-embedding result is selected from a 64--512-NFE sweep at or above data entropy, rather than a fixed-budget comparison.
FLM uses 1,024 steps, whereas FMLM and DFM (ESD) are distilled models using one step and four NFEs, respectively.
CoBit-S uses stochastic sampling at 256 NFEs~\citep{batzolis2026cobit}.
H-CoBit uses PMS.
DiLaDiff lists five continuous-prior steps and 32 discrete-decoder steps; the continuous part requires ten NFEs with self-conditioning.
JPEG-DLM uses the 32-step ODE configuration from Table~1 of version~1~\citep{yuan2026jpegdlm}.
Training data volume, model size, guidance, and sampling differ across these reported configurations.

\paragraph{Additional settings.}
The LM1B block uses length 128.
CoBit-S measures entropy with the BERT tokenizer, while JPEG-DLM uses GPT-2 tokenization~\citep{batzolis2026cobit,yuan2026jpegdlm}.
CoDAR and COSMOS use 512-token OpenWebText configurations and are therefore excluded from the 1,024-token block.
The CoDAR row uses 250 ancestral steps with decoder temperature 1.0.
CoDAR reports GPT-2 Large GenPPL and $n$-gram diversity~\citep{shen2026codar}.
A dash denotes a metric not reported for the selected configuration.

\begin{table*}[t]
\centering
\small
\renewcommand{\arraystretch}{1.06}
\setlength{\tabcolsep}{5pt}
\begin{tabular}{llrr}
\toprule
\rowcolor{TableHeader}
\textbf{Method} & \textbf{Generation budget} & \textbf{GenPPL $\downarrow$} & \textbf{Entropy} \\
\midrule
\rowcolor{TableEmbedding}
\multicolumn{4}{l}{\textbf{Token-Aligned Feature Representations}} \\
LangFlow~\citep{chen2026langflow} & 1,024 NFEs & 36.53 & 5.250 \\
\rowcolor{TableStripe}
RePlaid~\citep{yang2026replaid} & 64 steps & 48.50 & 5.500 \\
LDLM~\citep{meshchaninov2026ldlm} & 256 NFEs & 34.30 & 5.460 \\
\rowcolor{TableStripe}
ELF-B~\citep{hu2026elf} & 64 steps; SDE & 19.72 & 5.100 \\
DeltaFlow-P~\citep{guo2026deltaflow} & 32 steps; SDE & 21.23 & 5.084 \\
\rowcolor{TableStripe}
AURORA-LM-S~\citep{liang2026aurora} & 64 steps; SDE & 23.56 & 5.241 \\
Distilled emb. + ELF-M~\citep{zhang2026diffusibility} & Sweep: 64--512 NFEs & \textbf{17.80} & 5.450 \\
\rowcolor{TableEncoding}
\multicolumn{4}{l}{\textbf{Vocabulary-Indexed and Bitwise Representations}} \\
FLM~\citep{lee2026fmlm} & 1,024 steps & 62.23 & 5.330 \\
\rowcolor{TableStripe}
FMLM~\citep{lee2026fmlm} & 1 step$^\ast$ & 168.30 & 5.170 \\
DFM (ESD)~\citep{potaptchik2026dfm} & 4 NFEs$^\ast$ & 77.08 & 5.270 \\
\rowcolor{TableStripe}
CoBit-S~\citep{batzolis2026cobit} & 256 NFEs & \textbf{27.06} & 5.260 \\
H-CoBit + PMS~\citep{ollu2026hierarchical} & 256 NFEs & 50.40 & 5.460 \\
\rowcolor{TableLatent}
\multicolumn{4}{l}{\textbf{Span-Level Latent Representations}} \\
DiLaDiff~\citep{lemercier2026diladiff} & 5 cont. + 32 disc.$^\ast$ & 108.70 & 5.530 \\
\rowcolor{TableStripe}
JPEG-DLM~\citep{yuan2026jpegdlm} & 32 steps; ODE & \textbf{34.52} & 5.067 \\
\bottomrule
\end{tabular}
\caption{Reported unconditional generation on OpenWebText with 1,024-token sequences and generative perplexity (GenPPL) scored by GPT-2-Large. Bold marks the lowest reported GenPPL within each family. Budgets retain each source's step/NFE definition; $\ast$ marks distilled models. DiLaDiff lists continuous-prior and discrete-decoder steps. Sampling settings and additional LM1B results are recorded in Appendix~\ref{app:reported_results}.}
\label{tab:reported_unconditional}
\end{table*}

\begin{table*}[t]
\centering
\small
\renewcommand{\arraystretch}{1.06}
\setlength{\tabcolsep}{4pt}
\begin{tabularx}{\textwidth}{>{\raggedright\arraybackslash}Xp{0.24\textwidth}rr}
\toprule
\rowcolor{TableHeader}
\textbf{Method} & \textbf{Generation budget} & \textbf{GenPPL $\downarrow$} & \textbf{Entropy} \\
\midrule
\rowcolor{TableSection}
\multicolumn{4}{l}{\textbf{(a) LM1B, 128-token sequences}} \\
LangFlow~\citep{chen2026langflow} & 128 NFEs & 92.24 & 4.310 \\
\rowcolor{TableStripe}
LDLM~\citep{meshchaninov2026ldlm} & 1,024 NFEs & 57.40 & 4.360 \\
FLM~\citep{lee2026fmlm} & 1,024 steps & 96.91 & 4.290 \\
\rowcolor{TableStripe}
FMLM~\citep{lee2026fmlm} & 1 step & 119.34 & 4.160 \\
DFM (ESD)~\citep{potaptchik2026dfm} & 4 NFEs & 71.53 & 4.130 \\
\rowcolor{TableStripe}
CoBit-S~\citep{batzolis2026cobit} & 256 NFEs; stochastic & 59.76 & 4.310 \\
H-CoBit + PMS~\citep{ollu2026hierarchical} & 512 NFEs & \textbf{49.40} & 4.340 \\
\rowcolor{TableStripe}
JPEG-DLM~\citep{yuan2026jpegdlm} & 32-step ODE & 96.76 & 4.263 \\
\midrule
\rowcolor{TableSection}
\multicolumn{4}{l}{\textbf{(b) OpenWebText, 512-token sequences}} \\
CoDAR~\citep{shen2026codar} & 250 steps; ancestral & 160.39 & -- \\
\rowcolor{TableStripe}
COSMOS ($N=512$)~\citep{meshchaninov2025cosmos} & Source default & \textbf{55.00} & -- \\
\bottomrule
\end{tabularx}
\caption{Additional reported unconditional generation results. Bold marks the lowest reported GenPPL within each dataset/length block. CoDAR reports an $n$-gram diversity score rather than entropy; COSMOS also omits entropy in this table. LM1B entropy uses the evaluation tokenizer of each source.}
\label{tab:additional_generation}
\end{table*}

\subsection{Conditional Generation Protocols}
\label{app:conditional_protocols}
\begin{table*}[t]
\centering
\small
\renewcommand{\arraystretch}{1.06}
\setlength{\tabcolsep}{4pt}
\begin{tabularx}{\textwidth}{>{\raggedright\arraybackslash}Xp{0.19\textwidth}p{0.13\textwidth}rrr}
\toprule
\rowcolor{TableSection}
\multicolumn{6}{l}{\textbf{(a) XSum summarization}} \\
\rowcolor{TableHeader}
\textbf{Method} & \textbf{Representation} & \textbf{Protocol} & \textbf{R-1 $\uparrow$} & \textbf{R-2 $\uparrow$} & \textbf{R-L $\uparrow$} \\
\midrule
DiffuSeq$^{\dagger}$~\citep{lovelace2023latent} & Context-independent & Random & 18.90 & 1.30 & 13.60 \\
\rowcolor{TableStripe}
ELF-B~\citep{hu2026elf} & Contextualized & Default & 36.00 & 12.20 & 27.80 \\
DeltaFlow-P~\citep{guo2026deltaflow} & Contextualized & Default & 35.51 & 12.22 & 27.79 \\
\rowcolor{TableStripe}
AURORA-LM-S~\citep{liang2026aurora} & Contextualized & Default & 36.60 & 13.40 & 28.90 \\
BitLM-8B~\citep{zhuang2026bitlm} & Binary code & SFT, 8B & 26.05 & 6.44 & 20.12 \\
\rowcolor{TableStripe}
LD4LG (FLAN-T5)~\citep{lovelace2023latent} & Span latent (det.) & Random & \textbf{38.10} & \textbf{15.90} & 31.20 \\
SLD~\citep{zhu2025sld} & Span latent (det.) & Default & 34.24 & 12.38 & 27.77 \\
\rowcolor{TableStripe}
PLANNER~\citep{zhang2023planner} & Span latent (prob.) & Single & -- & -- & \textbf{33.97} \\
Diffusion LCM (7B-IT)~\citep{barrault2024lcm} & Span latent (det.) & IT, 7B & -- & -- & 23.71 \\
\midrule
\rowcolor{TableSection}
\multicolumn{6}{l}{\textbf{(b) QQP paraphrase generation}} \\
\rowcolor{TableHeader}
\textbf{Method} & \textbf{Representation} & \textbf{Selection} & \textbf{BLEU $\uparrow$} & \textbf{BERT $\uparrow$} & \textbf{R-L $\uparrow$} \\
\midrule
DiffuSeq~\citep{gong2023diffuseq} & Context-independent & MBR-10 & 24.13 & 83.65 & 58.80 \\
\rowcolor{TableStripe}
SeqDiffuSeq~\citep{yuan2024seqdiffuseq} & Context-independent & Single & 23.28 & 82.91 & -- \\
DINOISER~\citep{ye2024dinoiser} & Context-independent & LB-10 & 26.07 & -- & -- \\
\rowcolor{TableStripe}
Difformer~\citep{gao2024difformer} & Context-independent & b=1 & 28.52 & 83.80 & 60.15 \\
SSD-LM$^{\dagger}$~\citep{mahabadi2024tess} & Vocabulary logits & Default & 22.90 & 83.80 & 58.30 \\
\rowcolor{TableStripe}
TESS~\citep{mahabadi2024tess} & Vocabulary logits & Default & \textbf{30.20} & 85.70 & \textbf{62.20} \\
LD4LG (FLAN-T5)~\citep{lovelace2023latent} & Span latent (det.) & Random & -- & \textbf{85.80} & 59.70 \\
\bottomrule
\end{tabularx}
\caption{Reported conditional generation results, on a 0--100 metric scale. Bold marks the highest reported value for each metric within a task block. R-L denotes ROUGE-L and BERT denotes BERTScore. $\dagger$ marks task evaluations supplied by the cited source rather than the original method paper. SFT/IT denote task-supervised/instruction tuning; LB denotes length beam. Dashes denote unreported metrics. Protocols, including the reported BitLM discrepancy, appear in Appendix~\ref{app:conditional_protocols}.}
\label{tab:reported_conditional}
\end{table*}

Table~\ref{tab:reported_conditional} uses a 0--100 scale for ROUGE, BLEU, and BERTScore; scores originally reported between zero and one are multiplied by 100.
Metric implementations and candidate-selection protocols retain the source settings.
In particular, DINOISER reports sentence-level BLEU.
``Default'' refers to the cited paper's selected evaluation configuration, rather than a shared decoding protocol.

\paragraph{XSum.}
DiffuSeq is the reimplementation reported by LD4LG, and both rows use the source's random-output setting rather than MBR or oracle selection.
We use PLANNER's ordinary ROUGE-L of 33.97 rather than its oracle-of-ten result of 41.23.
ELF-B, DeltaFlow-P, and AURORA-LM-S use their reported task configurations; DeltaFlow uses 64 ODE steps with external CFG, and AURORA uses 32 ODE steps with CFG 2.
BitLM uses an 8B model pretrained on FineWeb and fine-tuned on XSum, with 15 denoising steps per four-token block and CFG 9.
Its table reports ROUGE-1/2/L of 26.05/6.44/20.12, whereas nearby prose gives 25.91/6.40/20.02; our summary consistently uses the table values.
The 7B Diffusion LCM result is instruction-tuned summarization without XSum-specific supervised fine-tuning.
LD4LG Table~7 lists the XSum scores 19.3/1.7/14.1 under DiffuSeq with MBR-5. Later work attributes the row to SeqDiffuSeq~\citep{liang2026aurora}.

\paragraph{QQP.}
DiffuSeq uses MBR selection among ten candidates; SeqDiffuSeq uses its single-output row.
DINOISER uses a length beam of ten with 20 denoising steps, requiring 200 NFEs, and no additional MBR candidate selection.
Difformer uses its $b=1$ row rather than the higher-scoring $b=10$ setting.
SSD-LM is evaluated by the TESS paper, allowing the two logit-based rows to share an evaluation source.
LD4LG uses its FLAN-T5-base random-output row; this table reports BERTScore and ROUGE-L but not BLEU.

\subsection{Supporting Capacity and Cost Measurements}
\label{app:capacity_cost}
Table~\ref{tab:representation_cost_interfaces} compares state shapes, update budgets, and the methods used to recover text.
\begin{table*}[t]
\centering
\small
\renewcommand{\arraystretch}{1.06}
\setlength{\tabcolsep}{4pt}
\begin{tabularx}{\textwidth}{p{0.35\textwidth}p{0.12\textwidth}p{0.19\textwidth}X}
\toprule
\rowcolor{TableHeader}
\textbf{Method} & \textbf{State shape} & \textbf{Generation budget} & \textbf{Text recovery} \\
\midrule
\rowcolor{TableEmbedding}
\multicolumn{4}{l}{\textbf{Token-Aligned Feature Representations}} \\
ELF-B~\citep{hu2026elf} & $L\times d$ & 64 SDE steps & Shared token-prediction network \\
\rowcolor{TableStripe}
CoDAR~\citep{shen2026codar} & $L\times d$ & 250 steps & Autoregressive decoder \\
\rowcolor{TableEncoding}
\multicolumn{4}{l}{\textbf{Vocabulary-Indexed and Bitwise Representations}} \\
FLM / FMLM~\citep{lee2026fmlm} & $L\times|\mathcal{V}|$ & 1,024 / 1 steps & Argmax \\
\rowcolor{TableStripe}
CoBit-S~\citep{batzolis2026cobit} & $L_c\times m$ & 256 NFEs & Bit thresholding and inverse codec \\
BitLM~\citep{zhuang2026bitlm} & $L\times18$ & 15 steps/block & Binary ID recovery; causal blocks \\
\rowcolor{TableLatent}
\multicolumn{4}{l}{\textbf{Span-Level Latent Representations}} \\
LD4LG~\citep{lovelace2023latent} & $M\times d$ & -- & Autoregressive decoder \\
\rowcolor{TableStripe}
DiLaDiff~\citep{lemercier2026diladiff} & $M\times d$ & 5 cont. + 32 disc. & Masked diffusion decoder \\
JPEG-DLM~\citep{yuan2026jpegdlm} & $M\times d$ & 32 ODE steps & Learned decoding module \\
\bottomrule
\end{tabularx}
\caption{Representation size, update budget, and recovery interfaces across representative methods. $L$ denotes token length, $L_c$ codec-symbol length, $m$ bits per symbol, and $M$ the number of latent positions. Budgets refer to configurations in Tables~\ref{tab:reported_unconditional}, \ref{tab:reported_conditional}, and~\ref{tab:additional_generation}; they retain source-specific step/NFE definitions. BitLM lists steps per block, and DiLaDiff separates prior and decoder steps. A dash indicates that no budget is selected here.}
\label{tab:representation_cost_interfaces}
\end{table*}

\paragraph{Capacity and cost.}
Figure~\ref{fig:capacity_cost}(a) uses COSMOS Table~3, with fixed latent width and training recipe as latent length varies.
Its BERT-based baseline differs in representation construction, so the dashed line is a reference rather than an isolated compression ablation.
Figure~\ref{fig:capacity_cost}(b) uses CoBit's matched profiling results (Table~3), which include a 12-layer, width-768 Transformer in both models.
The authors use BF16 on a GH200 with synthetic states and random targets.
LM1B training and generation use batches of 512 and 1,024, respectively, and both OpenWebText runs use batches of 64.
Generation uses 128 NFEs and excludes data loading, tokenization, text decoding, and scoring.
Peak VRAM reduction is the baseline-to-CoBit ratio, and throughput gain is the CoBit-to-baseline ratio.
Throughput counts tokenizer tokens for LM1B and codec symbols for OpenWebText.

\end{document}